\documentclass[letterpaper]{article} 
\usepackage{aaai2027}
\usepackage[hyphens]{url}  
\usepackage{graphicx} 
\usepackage{natbib}  
\usepackage{caption} 
\usepackage{algorithm}
\usepackage{algorithmic}
\usepackage{booktabs}
\usepackage{amsmath}
\usepackage{amssymb}
\usepackage{multirow}

\newcommand{\vigen}{ViGen}
\newcommand{\igm}{IGM}
\newcommand{\fsm}{FSM}
\newcommand{\vlm}{VLM}

\newcommand{\eg}{e.g.}

\graphicspath{{Figures/}}

\title{ViGen: Learning to Navigate Generated Video Trajectories\\ for Dynamic Image Editing}

\author{
    Lihui Luo\textsuperscript{\rm 1,4}\equalcontrib,
    Joongwon Chae\textsuperscript{\rm 1,4}\equalcontrib,
    Zichen Liang\textsuperscript{\rm 2},
    Peipei Ran\textsuperscript{\rm 3},
    Peiwu Qin\textsuperscript{\rm 4}\corresponding
}
\affiliations{
    \textsuperscript{\rm 1}Shenzhen International Graduate School, Tsinghua University, 2279 Lishui Road, Shenzhen 518055, China \\
    \textsuperscript{\rm 2}Nankai University, 38 Tongyan Road, Jinnan District, Tianjin 300350, China \\
    \textsuperscript{\rm 3}Institute of Media Technology and Experience Design, Huawei, Bantian, Longgang District, Shenzhen 518129, China \\
    \textsuperscript{\rm 4}Chinese Medicine Guangdong Laboratory, 2522 Huandao North Road, Hengqin, Zhuhai 519031, China \\
    luolh23@mails.tsinghua.edu.cn, qinpeiwu@hengqinlab.cn
}

\begin{document}

\maketitle

\begin{abstract}
Instruction-guided image editing remains difficult when an instruction describes a process and correctness depends on its completion stage, such as an action milestone, pose transition, camera motion, or staged semantic change. We call this setting \emph{dynamic editing} and introduce DynEdit, a four-class protocol that evaluates completion-stage correctness rather than appearance similarity alone. We present \vigen{}, which treats editing as temporal navigation over frames synthesized by a frozen video generator. \vigen{} jointly learns an Instruction Generation Module (\igm{}) that converts the instruction into a video-adaptive prompt and a Frame Selection Module (\fsm{}) that selects the target completion stage. Both policies are trained with a GRPO-style group-relative policy gradient using a multidimensional Vision-Language-Model (\vlm{}) reward and bias-aware shuffle-and-remap procedure. Controlled experiments separate learning from reranking. On identical trajectories and candidate frames, \vigen{}'s 8B \fsm{} reaches $76.9\%$ category-balanced stage-completion accuracy, compared with $65.6\%$ for a single-call 235B \vlm{} selector. With the backbone, candidate budget, and selector fixed, learned instruction mapping also outperforms fixed prompting. Blind human judgments are consistent with these gains, and frames selected by the same pipeline improve a downstream editor. Together, the results show that learned prompt mapping and completion-stage selection turn generated video trajectories into an effective representation for dynamic image editing and data construction.
\end{abstract}

\section{Introduction}

Consider the stage-specific instruction \emph{``the dog begins turning to the right.''} Correctness depends not only on appearance but also on where the transformation stops along a plausible progression of pose and viewpoint. Instruction-guided editing has advanced through methods such as SDEdit, Prompt-to-Prompt, ControlNet, and InstructPix2Pix~\cite{meng2022sde,hertz2023prompt,zhang2023controlnet,brooks2023instruct}. Yet most editors still produce one endpoint through a direct image-to-image mapping~\cite{brooks2023instruct,avrahami2022blended}; this is effective for many static changes but poorly represents instructions that imply intermediate states, gradual transitions, or a particular completion stage.

We call such completion-dependent cases \emph{dynamic edits}. They include action progression, pose transition, camera motion, and staged semantic change. Video generators naturally expose intermediate states~\cite{ho2022video,blattmann2023video,wan2025}, and Frame2Frame already demonstrates that image editing can proceed through a generated trajectory followed by frame selection~\cite{rotstein2025pathways}. Stage selection itself is therefore not new. What remains missing is an operational definition, a taxonomy, and an evaluation protocol that make completion dependence measurable. In particular, evaluation should distinguish whether a desired state is present anywhere in the generated trajectory from whether a selector successfully chooses it; otherwise generation failure and selection failure are conflated.

Video-trajectory pipelines also leave two technical limitations. First, fixed video prompts do not adapt the generated path to the source image and requested completion stage, while one-shot VLM selectors are not trained for the task-dependent stopping point: an action onset may occur early, a stable transitional pose near the middle, and a fully developed viewpoint change later. Second, when candidates are arranged in a grid, VLM scores can depend on card position rather than content, making reward supervision inconsistent across equivalent permutations. The data problem mirrors the editing problem: large image-text corpora such as DiffusionDB and LAION-5B~\cite{wang2022diffusiondb,schuhmann2022laion} do not provide temporally organized editing trajectories or completion-stage labels.

\begin{figure}[t]
\centering
\includegraphics[width=\columnwidth]{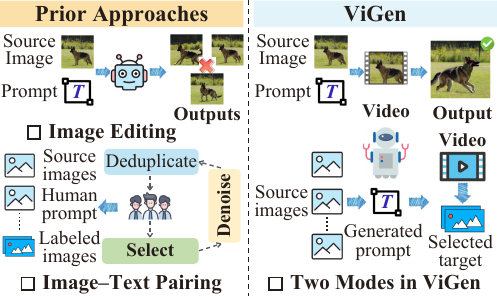}
\caption{Direct editing and manual pair construction (left) versus video-guided editing and automatic pairing in \vigen{}.}
\label{fig:pre}
\end{figure}

We address these gaps with DynEdit and \vigen{} (Figure~\ref{fig:pre}). \vigen{} casts editing as temporal navigation over a frozen video trajectory. An Instruction Generation Module (\igm{}) produces a video-adaptive prompt, and a Frame Selection Module (\fsm{}) chooses the completion stage. The two roles share DARL-LoRA and are jointly optimized with a group-relative policy gradient~\cite{shao2024deepseekmath}.

To isolate learning from reranking, we use two disjoint controls. A fixed-trajectory selector swap holds the prompt, video, and candidate frames constant while changing only the selector. A fixed-backbone prompt--selector factorial separately varies prompt generation and frame selection.

Our contributions are:
\begin{enumerate}
\item \textbf{Making completion-stage editing measurable.} We formulate dynamic editing as completion-stage-aware image editing and introduce DynEdit, a four-class protocol that separates trajectory Reachability from conditional selection accuracy.
\item \textbf{Learning to navigate generated video trajectories.} We jointly train video-adaptive prompt generation and completion-stage selection through shared DARL-LoRA, group-relative rewards, and position-bias-aware scoring.
\item \textbf{Isolating what is learned and reusing what is selected.} Fixed-trajectory and prompt--selector factorial controls isolate the two learned roles, while the same pipeline converts single images into filtered editing pairs that improve a downstream editor.
\end{enumerate}

\section{Related Work}

\paragraph{Instruction-Guided Image Editing.}
Diffusion-based editors~\cite{brooks2023instruct,meng2022sde,hertz2023prompt,zhang2023controlnet,avrahami2022blended}, GAN manipulation~\cite{pan2023draggan}, and MLLM-guided methods~\cite{chen2024mgie,wang2024smartedit} improve direct or localized editing. Controllability modules~\cite{li2023gligen,ye2023ipadapter,bar2023pix2pix,liu2022composable} further constrain content, but these approaches target image content or layout rather than a completion stage along a trajectory.

\paragraph{Video Generation for Temporal Content.}
Video generators expose trajectories unavailable to single-image models~\cite{ho2022video,ho2022imagen,wan2025}. AURORA~\cite{krojer2024aurora} derives action-centric pairs from videos and simulation, while ByteMorph~\cite{chang2025bytemorph} targets non-rigid motion editing. Frame2Frame~\cite{rotstein2025pathways} uses a pretrained VLM to prompt video generation and select a frame; IF-Edit~\cite{zhang2026ifedit} repurposes image-to-video models as zero-shot editors, and ChronoEdit~\cite{chronoedit2025} models temporally consistent endpoints. InstructMove~\cite{cao2025instructmove} learns from video frame pairs, ADIEE~\cite{chen2025adiee} scores edits, and ELECT~\cite{kim2025elect} selects seeds or prompts early in denoising. \vigen{} instead learns both prompt generation and completion-stage selection, separates Reachability from CondSel, mitigates position bias, and reuses selected stages as training pairs.

\begin{figure*}[t]
\centering
\includegraphics[width=\textwidth]{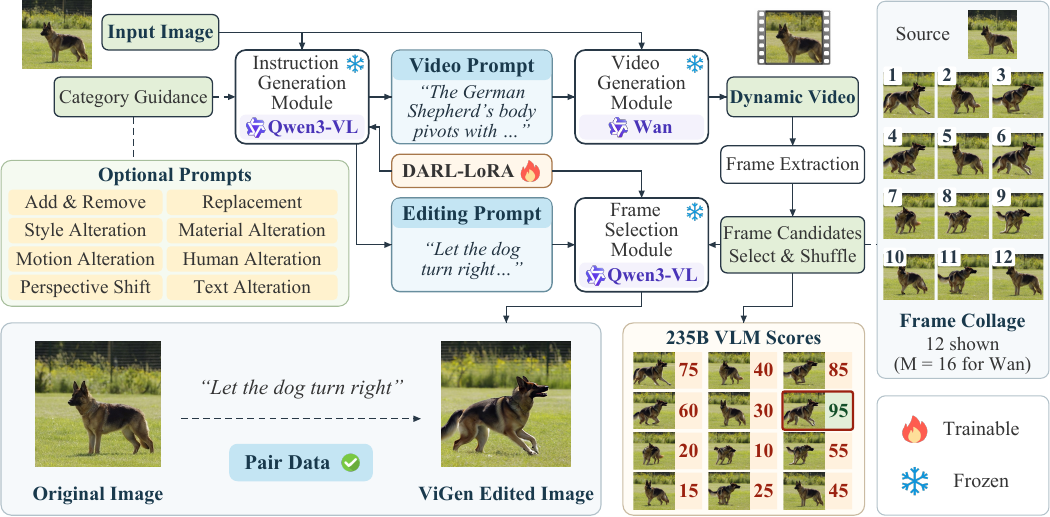}
\caption{Overview of \vigen{}. Users supply $T$ in standard editing; the data engine generates it (shown). IGM and FSM share DARL-LoRA. FSM ranks frames given $T$. The 235B scores guide training and data filtering. Wan2.2 uses $M{=}16$.}
\label{fig:architecture}
\end{figure*}

\paragraph{Reinforcement Learning and Multimodal Rewards.}
RLHF and visual preference models provide scalable alignment signals~\cite{ouyang2022training,bai2022training,kirstain2023pickapic,xu2023imagereward}. Group-relative policy gradients remove the need for a value network through within-group normalization~\cite{shao2024deepseekmath}; multimodal models~\cite{radford2021learning,li2023blip,liu2023llava,wu2023qwenvl} provide a basis for visual rewards.

\paragraph{Evaluation Bias.}
Preference judgments are sensitive to presentation order~\cite{tian2025position,shi2024judging}. We randomize grid order and inverse-remap scores; unlike temporal-selection~\cite{zhang2016video} and action-recognition~\cite{carreira2017quin,feichtenhofer2019slowfast} on observed sequences, our candidates come from synthesized, instruction-conditioned trajectories.

\section{Dynamic Editing: Definition, Taxonomy, and Protocol}

Existing motion-aware and continuous-strength editors do not explicitly evaluate whether a naturally phrased instruction terminates at the intended completion stage along a generated trajectory. We address this evaluation gap before introducing the method.

\paragraph{Definition.}
We use \emph{dynamic editing} as the paper-title shorthand for \emph{process-sensitive editing}: edits whose correctness depends on a plausible transformation path. We distinguish two cases. A \emph{stage-specific edit} explicitly targets an interior state (\eg, ``halfway open''); a \emph{dynamic endpoint edit} invokes an action or camera process but may correctly terminate at its endpoint (\eg, ``turn right'' or ``zoom in''). Formally, for a trajectory family $\Phi(I_0,T,s)$ with $s\in[0,1]$, the target is $s^\star\in(0,1]$; only the stage-specific subset requires $s^\star\in(0,1)$. Static controls are fully specified without reference to a transformation path. This distinction prevents the taxonomy from treating every action verb as an interior-stage request.

\paragraph{Taxonomy.}
We instantiate four process classes: \textbf{(i) action progression} (\eg, walking$\rightarrow$running, glancing$\rightarrow$turning); \textbf{(ii) pose transition}; \textbf{(iii) camera motion} (zoom, pan, track, orbit); and \textbf{(iv) staged semantic change} (\eg, day$\rightarrow$dusk, closed$\rightarrow$blooming). An expert team assigned and reviewed overlapping edit-type tags under a shared rubric. In the order above, tag sizes $n_c$ are 52, 85, 71 and 66; 47 requests carry the static tag (12 pure-static, 35 mixed). Each tag uses the whole-request binary label. Each process-sensitive instruction is additionally labeled as stage-specific or endpoint-targeted, so class (what changes) is not conflated with stage specificity (where it should stop).

\paragraph{DynEdit protocol.}
We re-annotate TEdBench~\cite{kawar2023tedbench} (the original Imagic benchmark of $\sim$100 complex editing pairs); TEdBench itself is \emph{not} a temporal-stage benchmark. Two annotators assign process/static and stage-specific/endpoint labels (taxonomy Cohen's $\kappa{=}0.79$; third-annotator tie-break). For every method, three blind annotators label the \emph{selected output} for instruction satisfaction, giving StageAcc $=\Pr(y_{i,\hat{j}}{=}1)$. Failures carry no early/late label. For the shared Wan2.2 trajectories, annotators additionally label every candidate frame $y_{i,j}\in\{0,1\}$; these labels give reachability $\Pr(\exists j:y_{i,j}{=}1)$ and conditional selection accuracy $\Pr(y_{i,\hat{j}}{=}1\mid\exists j:y_{i,j}{=}1)$. These raw per-frame labels achieve nominal Krippendorff's $\alpha{=}0.73$. A frozen Qwen3-VL-8B-Instruct pre-filter uses one fixed binary-JSON prompt with greedy decoding (maximum 128 new tokens); human majority vote is final for every output. This evaluator is separate from the 235B reward model, and all test images are disjoint from training.

\section{Method}

\subsection{Overall Framework}
\begin{figure*}[t]
\centering
\includegraphics[width=\textwidth]{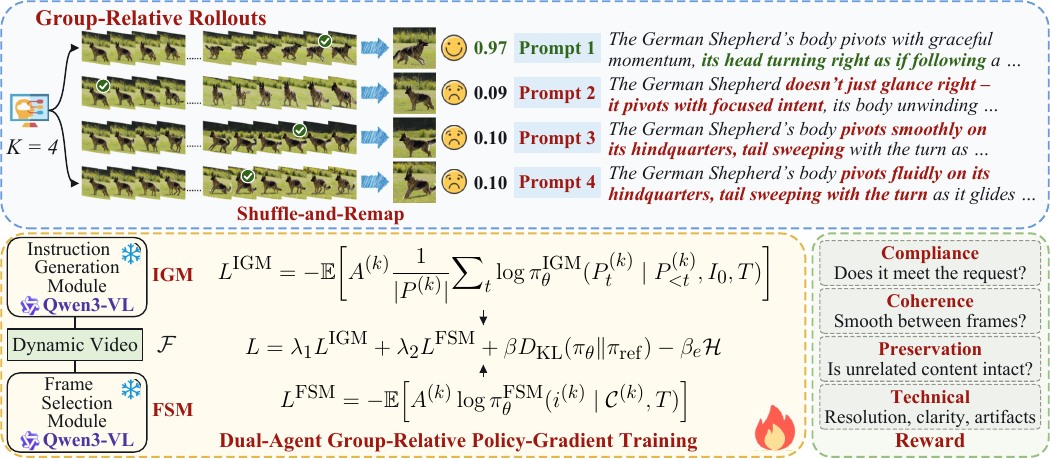}
\caption{Dual-agent group-relative policy-gradient training. Each rollout contains a trajectory and an FSM-selected frame. Snowflakes denote the frozen Qwen3-VL base.}
\label{fig:grpo}
\end{figure*}

We formulate editing as temporal navigation over intermediate states rather than a single direct transformation. Given $I_0\in\mathbb{R}^{H\times W\times 3}$ and instruction $T$, \vigen{} has three stages (Figure~\ref{fig:architecture}) and supports a standard mode (image$+$instruction) and a data-engine mode (image only, instruction synthesized). The \textbf{Instruction Generation Module} (\igm{}) generates a video-adaptive prompt $P\sim\pi_\theta^{\mathrm{IGM}}(\cdot\mid I_0,T)$; a frozen generator produces $\mathcal{F}=\mathcal{G}(I_0,P)=\{f_1,\dots,f_N\}$; and the \textbf{Frame Selection Module} (\fsm{}) selects $f^\star=c_{i^\star}$, $i^\star\sim\pi_\theta^{\mathrm{FSM}}(\cdot\mid\mathcal{C},T)$, from candidates $\mathcal{C}=\{c_1,\dots,c_M\}$. IGM and FSM share one trainable \textbf{Dual-Agent Reinforcement Learning LoRA} (DARL-LoRA) adapter $\theta$ on frozen Qwen3-VL-8B; role-specific prompts and inputs distinguish them, and FSM adds a scoring head. Selected-frame rewards jointly update the shared adapter and head.

\subsection{Instruction Generation Module}

\igm{} invokes frozen Qwen3-VL-8B~\cite{qwen3vl2025} through our shared DARL-LoRA adapter, which follows the low-rank adaptation parameterization of LoRA~\cite{hu2021lora}; its role prompt and image--instruction input produce a temporally executable video prompt. Its objective includes the downstream \fsm{} decision:
\begin{equation}
\begin{aligned}
J^{\mathrm{IGM}}(\theta)
={}&\mathbb{E}_{(I_0,T)\sim\mathcal{D}}
\mathbb{E}_{P\sim\pi_\theta^{\mathrm{IGM}}(\cdot\mid I_0,T)}\Big[
\\
&\mathbb{E}_{i\sim\pi_\theta^{\mathrm{FSM}}(\cdot\mid\mathcal{C}(P),T)}
\big[R(I_0,\mathcal{C}(P),i,T)\big]\Big].
\end{aligned}
\end{equation}
Here $\mathcal{C}(P)=\mathcal{S}_M(\mathcal{G}(I_0,P))$, and $R(I_0,\mathcal{C},i,T)$ is the shuffle-remapped reward of selected frame $c_i$ (with its neighbor strip for coherence), matching Algorithm~\ref{alg:grpo}. A system prompt enforces transformation-centric, 2--3 sentence outputs with transition verbs; we sample at temperature $\tau{=}1.0$, nucleus $p{=}0.95$, top-$k{=}50$ to preserve exploration.

\subsection{Video Generation Backbone}

We use the frozen \texttt{Wan-AI/Wan2.2-TI2V-5B} checkpoint from the official repository~\cite{wan2025,wan22repo}, preserving pretrained temporal priors and concentrating optimization on DARL-LoRA and the FSM scoring head. It takes $I_0$ and prompt $P$ and outputs $N{=}121$ frames at $1280\times704$ (50 UniPC steps, guidance $5.0$, shift $5.0$). We build a compact candidate set spanning early, middle, and late stages by uniform temporal sampling:
\begin{equation}
c_m=f_{\left\lfloor\frac{(m-1)(N-1)}{M-1}\right\rfloor+1},\quad m=1,\dots,M,\ M=16.
\end{equation}
For closed-source API backbones (Seedance~\cite{seedance2025}, Veo~\cite{veo2025}, Runway Gen-3~\cite{runwaygen3}), we set $M{=}12$ to satisfy per-call budgets. Each candidate keeps its original temporal index so that shuffling for bias mitigation never destroys chronological semantics.

\subsection{Frame Selection Module}

\fsm{} reuses $\theta$ with a per-card role prompt and scoring head. Given $\mathcal{C}$ and the original instruction $T$ (not the generated video prompt $P$), it encodes each indexed card separately. An affine head maps its last valid token state to $h_i$, giving selection probabilities
\begin{equation}
p_i=\frac{\exp(h_i/\tau_s)}{\sum_{j=1}^M\exp(h_j/\tau_s)},\quad \tau_s=0.1.
\end{equation}
The deployed 8B \fsm{} takes the argmax; the one-call 235B selector in Table~\ref{tab:stageselect} is an external hosted-API control. Given $I_0$ and $T$, the \vlm{} scores the \emph{whole candidate set at once} in a labeled grid, returning four scores per cell. Each cell is a composite card: the candidate frame for compliance/preservation/technical quality plus its ordered original-index mini-strip $\{c_{i-1},c_i,c_{i+1}\}$ for temporal coherence (adjacent samples, repeating endpoints). Shuffling permutes cards, not frames within a strip, so temporal adjacency is preserved while card position is randomized; no extra coherence call is required. Training uses $S{=}5$ independent shuffles per candidate set, each a \emph{separate} \vlm{} call. We average inverse-remapped component scores before weighting and applying the penalty.

\subsection{Reward Design}

A Qwen3-VL-235B model~\cite{qwen3vl2025} scores each sampled index $i$ on four dimensions:
\begin{equation}
\begin{aligned}
R(I_0,\mathcal{C},i,T)={}&w_c R_{\text{compliance}}+w_s R_{\text{coherence}}\\
&+w_p R_{\text{preservation}}+w_t R_{\text{technical}}.
\end{aligned}
\end{equation}
$R_{\text{compliance}}$, $R_{\text{preservation}}$, and $R_{\text{technical}}$ are scored on each candidate frame; $R_{\text{coherence}}$ (\emph{temporal coherence}) is scored on the strip $\{c_{i-1},c_i,c_{i+1}\}$, rewarding a smooth transition into the chosen stage rather than an abrupt jump (the ablation keeps the strip and renormalizes the other weights). Each $\hat R_d$ (0--100) is normalized to $[0,1]$; we set $w_c{=}0.50$, $w_s{=}w_p{=}0.20$, $w_t{=}0.10$. A \textbf{strict penalty} scales the total reward by $0.25$ when mean $R_{\text{compliance}}<0.5$. The evaluator returns structured JSON. The teacher selects the argmax.

\subsection{Group-Relative Policy-Gradient Training}

Inspired by GRPO~\cite{shao2024deepseekmath}, we remove the value network and normalize rewards within each sampled group. Because the implementation takes exactly one gradient step on each fresh group, it does \emph{not} use a PPO clipped-ratio surrogate; instead, it applies an on-policy group-relative REINFORCE objective with KL regularization against a frozen SFT snapshot of DARL-LoRA (Figure~\ref{fig:grpo}, Algorithm~\ref{alg:grpo}):
\begin{equation}
\label{eq:loss}
L=\lambda_1 L^{\mathrm{IGM}}+\lambda_2 L^{\mathrm{FSM}}+\beta D_{\text{KL}}-\beta_e\mathcal{H},
\end{equation}
\begin{equation}
\begin{aligned}
L^{\mathrm{IGM}}&=-\mathbb{E}\!\left[A\,\frac{1}{|P|}\sum_t \log \pi_\theta^{\mathrm{IGM}}(P_t\mid P_{<t},I_0,T)\right],\\
L^{\mathrm{FSM}}&=-\mathbb{E}\!\left[A\,\log \pi_\theta^{\mathrm{FSM}}(i\mid\mathcal{C},T)\right].
\end{aligned}
\end{equation}
Here $A$ is stop-gradient group-normalized reward, with $\sum_k A^{(k)}{=}0$ and unit second moment for retained groups; $D_{\text{KL}}(\pi_\theta\|\pi_{\text{ref}})$ regularizes the two role-conditioned policies toward the same frozen SFT DARL-LoRA reference, and $\mathcal{H}$ is their entropy. The FSM KL is $\sum_i p_i\log(p_i/q_i)$, with $q$ from the frozen SFT adapter and head on the same inputs at $\tau_s=0.1$. Role weighting (Eq.~5) and length normalization (Eq.~6) yield a surrogate gradient that is generally biased for Eq.~1. Hyperparameters are $\lambda_1{=}1.0$, $\lambda_2{=}5.0$, $\beta{=}0.02$, and $\beta_e{=}0.01$. At $K=4$, $|A^{(k)}|\leq\sqrt{3}<2$, so advantage clipping is inactive. Gradient-norm clipping at $1.0$ is separate.

\begin{algorithm}[tb]
\caption{Dual-Agent Group-Relative Policy Gradient for \vigen{}}
\label{alg:grpo}
\textbf{Input}: batch $(I_0,T)$, group size $K$, policies $\pi_\theta^{\mathrm{IGM}},\pi_\theta^{\mathrm{FSM}}$\\
\textbf{Output}: updated policies
\begin{algorithmic}[1]
\FOR{$k=1$ to $K$}
\STATE Sample prompt $P^{(k)}\sim\pi_\theta^{\mathrm{IGM}}(\cdot\mid I_0,T)$
\STATE Generate video $\mathcal{F}^{(k)}=\mathcal{G}(I_0,P^{(k)})$
\STATE Build candidates $\mathcal{C}^{(k)}$ by uniform temporal sampling
\STATE For $S{=}5$ shuffles: permute composite cards (candidate + ordered temporal mini-strip), score all cards in one \vlm{} call, remap; average the $S$ score vectors
\STATE Sample $i^{(k)}\sim\pi_\theta^{\mathrm{FSM}}(\cdot\mid\mathcal{C}^{(k)},T)$; set $r^{(k)}$ = remapped reward of $c^{(k)}_{i^{(k)}}$ (coherence uses neighbors)
\ENDFOR
\STATE Normalize rewards within group to advantages $A^{(k)}$
\STATE Take one on-policy gradient step on \igm{}/\fsm{} using $A^{(k)}$; add KL and entropy terms (Eq.~\ref{eq:loss})
\STATE \textbf{return} $\pi_\theta^{\mathrm{IGM}},\pi_\theta^{\mathrm{FSM}}$
\end{algorithmic}
\end{algorithm}

\paragraph{Training details.}
Each step draws $B{=}8$ inputs $\times\,K{=}4$ prompt/trajectory rollouts ($32$ trajectories/step). \igm{} uses the mean token log-probability of the sampled prompt; \fsm{} uses the categorical log-probability $\log p_i$ of the sampled cell. Their weighted losses update DARL-LoRA and the FSM head in one backward pass. Joint SFT uses a role-tagged mixture ($\sim$4k instruction$\rightarrow$prompt and $\sim$3k candidate-set/best-index examples); a frozen snapshot is the shared KL reference.

\subsection{Automatic Dynamic Editing Data Engine}

When only $I_0$ is available, \vigen{} infers candidate editing prompts from image semantics, runs each through the backbone, and lets \fsm{} pick a high-quality frame. Each exported tuple is
\begin{equation}
\mathcal{D}_{\text{auto}}=\{I_0,T_e,P,f^\star,i^\star,r_c,r_s,r_p,r_t\},
\end{equation}
recording the instruction, mapped prompt, selected frame and index, and four reward components. A rule-based acceptance policy over compliance, preservation, and artifact severity, plus near-duplicate removal within each source group, closes the loop between editing and dataset construction.

\begin{table*}[t]
\centering
\small
\setlength{\tabcolsep}{2.8pt}
\begin{tabular}{@{}lcccccccc@{}}
\toprule
\textbf{Method} & Cand. & Wall\,s & StageAcc$\uparrow$ & Reach.$\uparrow$ & CondSel$\uparrow$ & CLIP-T$\uparrow$ & DINO-P$\uparrow$ & MUSIQ$\uparrow$ \\
\midrule
InstructPix2Pix               & 1  & 8   & 44.9 & --   & --   & 0.267 & 0.832 & 68.4 \\
Qwen-Image-Edit               & 1  & 13  & 52.3 & --   & --   & 0.293 & 0.845 & 70.5 \\
Qwen-Image-Edit, best-16      & 16 & 208 & 63.3 & --   & --   & 0.301 & 0.851 & 71.6 \\
Step1X-Edit, best-16         & 16 & 192 & 61.9 & --   & --   & 0.297 & 0.848 & 70.9 \\
Frame2Frame                   & 16 & 110 & 58.9 & --   & --   & 0.303 & 0.826 & 64.8 \\
Wan2.2, middle frame          & 16 & 94  & 55.6 & 84.0 & 66.3 & 0.308 & 0.815 & 61.2 \\
Wan2.2 + 235B best-16         & 16 & 102 & 65.6 & 84.0 & 78.1 & 0.314 & 0.838 & 66.5 \\
\textbf{ViGen}                & 16 & 96  & \textbf{76.9} & 84.0 & \textbf{91.4} & \textbf{0.326} & \textbf{0.856} & \textbf{72.4} \\
\bottomrule
\end{tabular}
\caption{Comparison on all 100 TEdBench prompts. The three Wan2.2 selectors share each prompt/seed trajectory (seeds 0--2). Other rows use one run. CondSel is the mean of per-seed conditional accuracies. For single outputs, Reach equals StageAcc and CondSel is 100\% when defined. Other dashes denote unavailable candidate labels; time includes selection/API latency.}
\label{tab:stageselect}
\end{table*}

\section{Experiments}

\subsection{Setup}

\paragraph{Benchmarks.}
We evaluate on \textbf{TEdBench}~\cite{kawar2023tedbench}, re-annotated with DynEdit labels, and the 200-example \textbf{IP2P-200} subset hosted on Hugging Face~\cite{brooks2023instruct,felixdoingai2026ip2p200}. Tables~\ref{tab:stageselect} and~\ref{tab:factorial} weight edit types equally across all 100 TEdBench prompts. For $k_{cs}$ successes and $r_{cs}$ reachable cases of type $c$, StageAcc, Reach and CondSel (\%) are $A_s=20\sum_c k_{cs}/n_c$, $R_s=20\sum_c r_{cs}/n_c$ and $100A_s/R_s$. We average over seeds $s$ before rounding. Micro scores weight prompt--seed pairs equally. In tag order, IP2P and Qwen successes are $(20,30,22,27,37)$ and $(34,39,25,24,37)$; FSM totals over three seeds are $(122,190,151,144,124)$ with denominators $3n_c$.

\paragraph{Metrics.}
CLIP uses OpenAI ViT-L/14 and mean cosine similarity between L2-normalized embeddings~\cite{radford2021learning}. Tables~\ref{tab:stageselect} and~\ref{tab:factorial} pair outputs with original instructions (CLIP-T). Table~\ref{tab:main} pairs outputs with benchmark target captions (CLIP). DINO-P is full-image source--output preservation, computed from normalized CLS embeddings of \texttt{facebook/dinov2-large}~\cite{oquab2024dinov2}. We also report source--output LPIPS~\cite{zhang2018unreasonable} and MUSIQ~\cite{ke2021musiq}. FID compares target and output distributions using Inception-v3 features~\cite{heusel2017gans} but is descriptive because finite-sample FID is biased~\cite{chong2020unbiasedfid}; no small-gap ranking claim is made.

\paragraph{Implementation and reproducibility.}
ChronoEdit uses the official 14B checkpoint (50 steps, 1024 pixels); ByteMorpher uses the official code and \texttt{ByteMorpher/dit.safetensors} (FLUX.1-dev, $512\times512$, 25 steps, guidance $3.5$, seed 42). We rerun each once with unmodified instructions under the shared harness. \igm{}/\fsm{} share one rank-8 DARL-LoRA adapter ($\alpha{=}16$, dropout $0.05$) on 4-bit Qwen3-VL-8B; the reward model is Qwen3-VL-235B-A22B. The exact local Wan repository commit was not retained. Policies are SFT-initialized and trained with $K{=}4$, lr $2\times10^{-5}$, KL $0.02$, and entropy $0.01$ for $100\times10$ steps. Automatic \vigen{} metrics use seeds $\{0,1,2\}$. Qwen and Step1X best-16 each use one run with candidate seeds 0--15 and one unshuffled 235B call (compliance/preservation/quality weights $0.625/0.25/0.125$, same compliance penalty).

\paragraph{Data and code availability.}
The archive includes training/inference code, the DARL-LoRA configuration, reward prompts, candidate extraction and micro evaluation. Per-example labels, full counts and raw teacher outputs are outside the archive.

\begin{table}[t]
\centering
\small
\setlength{\tabcolsep}{2.8pt}
\begin{tabular}{@{}lccccc@{}}
\toprule
\multirow{2}{*}{\textbf{Method}} & \multicolumn{3}{c}{\textbf{TEdBench}} & \multicolumn{2}{c}{\textbf{IP2P-200}} \\
\cmidrule(lr){2-4}\cmidrule(l){5-6}
 & CLIP$\uparrow$ & LPIPS$\downarrow$ & FID$^{\dagger}\downarrow$ & CLIP$\uparrow$ & FID$^{\dagger}\downarrow$ \\
\midrule
InstructPix2Pix & 0.267 & 0.331 & 24.2 & 0.284 & 24.9 \\
Step1X-Edit    & 0.286 & 0.315 & 21.3 & 0.305 & 22.4 \\
AURORA          & 0.292 & 0.310 & 20.8 & 0.310 & 22.2 \\
ByteMorpher     & 0.296 & 0.311 & 21.2 & 0.312 & 21.8 \\
BAGEL           & 0.290 & 0.311 & 20.9 & 0.309 & 22.1 \\
ChronoEdit      & 0.287 & 0.313 & 21.1 & 0.308 & 21.9 \\
IF-Edit         & 0.307 & 0.310 & 20.5 & 0.311 & 21.4 \\
Qwen-Image-Edit & 0.312 & 0.296 & 19.4 & 0.317 & 21.2 \\
\textbf{ViGen (ours)} & \textbf{0.326} & \textbf{0.285} & 18.1 & \textbf{0.321} & 20.9 \\
\midrule
\multicolumn{6}{@{}l}{\textit{ViGen with alternative video backbones (TEdBench)}}\\
ViGen-Seedance 2.0 & 0.374 & 0.214 & 14.9 & -- & -- \\
ViGen-Veo 3.1      & 0.321 & 0.286 & 18.5 & -- & -- \\
ViGen-Runway Gen-3 & 0.315 & 0.294 & 19.4 & -- & -- \\
ViGen-Wan2.2       & 0.326 & 0.285 & 18.1 & -- & -- \\
\bottomrule
\end{tabular}
\caption{TEdBench and IP2P-200. \vigen{} rows are 3-seed means; baselines are single runs. $^{\dagger}$FID is descriptive only.}
\label{tab:main}
\end{table}

\begin{table}[t]
\centering
\small
\begin{tabular}{@{}lccc@{}}
\toprule
\textbf{Variant} & CLIP$\uparrow$ & LPIPS$\downarrow$ & FID$^{\dagger}\downarrow$ \\
\midrule
w/o \igm{} (raw instruction) & 0.301 & 0.301 & 19.6 \\
w/o \fsm{} (middle frame)     & 0.308 & 0.296 & 19.1 \\
w/o group-relative RL      & 0.279 & 0.317 & 21.5 \\
w/o temporal coherence        & 0.285 & 0.312 & 20.8 \\
\textbf{Full ViGen}           & \textbf{0.326} & \textbf{0.285} & 18.1 \\
\bottomrule
\end{tabular}
\caption{TEdBench ablation. $^{\dagger}$FID is descriptive only.}
\label{tab:ablation}
\end{table}

\subsection{Main Results}

Table~\ref{tab:main} compares direct editors and task-aligned video/data-driven methods. \vigen{} achieves the highest CLIP and lowest LPIPS among the evaluated Wan2.2-based and image-editing comparisons, including Step1X-Edit~\cite{step1xedit2025}, BAGEL~\cite{bagel2025}, and Qwen-Image-Edit~\cite{qwenimageedit2025}. With five shuffled 235B calls per 16 candidates, IF-Edit, FLUX.2-dev~\cite{flux2dev} and FLUX.2-dev with frozen \igm{} (image-target prompt) score $68/73/76\%$ micro StageAcc. Compared with FLUX.2-dev plus \igm{}, \vigen{} ($77\%$) gains $1.0$ point overall and $5.6$ on intermediate edits. Both intervals include zero ($[-6.0,7.7]$, $[-8.3,19.4]$).

\subsection{Fair Comparison: Learning vs.\ Reranking}

\textbf{(i) Does the learned selector help?} Holding the prompt, seed, video, and candidate frames \emph{identical} and swapping only the selector (the three Wan2.2 rows of Table~\ref{tab:stageselect}), the learned 8B \fsm{} raises CondSel from $78.1\%$ to $91.4\%$ ($+13.3$ points) over a Frame2Frame-style single-call 235B \vlm{} selector. Against five shuffled teacher calls, micro StageAcc is $231/300$ versus $211/300$ ($+6.7$ points, 95\% CI $[1.7,11.7]$). The gain over hard-argmax distillation ($72.7\%$) is $4.3$ points $[1.0,8.0]$. \textbf{(ii) Does the learned prompt help?} Separately, \igm{} changes the prompt and hence the trajectory. The full $3{\times}2$ factorial (Table~\ref{tab:factorial}) disentangles the two: down any column the learned prompt beats a fixed template and the raw instruction, and across any row the learned selector beats the 235B selector on the same candidates. Paired prompt bootstraps keep seeds together (unadjusted 95\% intervals conditional on seeds and checkpoints). We use exact convolution and inverse-CDF percentiles for the teacher, otherwise 20,000 draws (seed 20261026) and linear percentiles.

\begin{table}[t]
\centering
\small
\setlength{\tabcolsep}{2.8pt}
\begin{tabular}{@{}lcc@{}}
\toprule
\textbf{Prompt} & 235B selector & \fsm{} (ours) \\
\midrule
raw instruction & $0.305/60.1$ & $0.315/68.3$ \\
fixed template  & $0.309/62.4$ & $0.319/71.0$ \\
\igm{} (learned) & $0.314/65.6$ & $\mathbf{0.326}/\mathbf{76.9}$ \\
\bottomrule
\end{tabular}
\caption{Full $3{\times}2$ factorial on TEdBench, as CLIP-T\,/\,StageAcc. All cells use Wan seeds 0, 1, and 2.}
\label{tab:factorial}
\end{table}

\subsection{User Study and Task-Aligned Metrics}

\begin{figure}[t]
\centering
\includegraphics[width=\columnwidth]{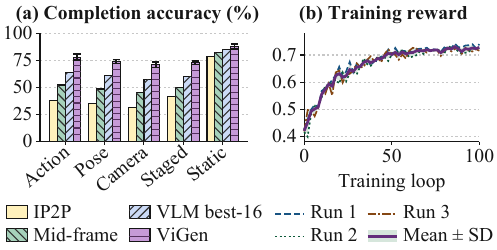}
\caption{(a) Task-aligned completion accuracy by edit type on TEdBench. Single-run baselines have no seed error bars. (b) Group-relative training reward over loops. Both panels show \vigen{} means and $\pm1$ s.d. over seeds 0, 1, and 2.}
\label{fig:budget}
\end{figure}

In a blind study, 20 raters evaluated 60 prompts with at least three ratings per pair; left/right order was randomized and preference and MOS were collected separately. \vigen{} wins a clear majority against every baseline (Table~\ref{tab:user}). Its advantage concentrates on action, pose, and camera edits while performance on static-tagged requests remains competitive (Figure~\ref{fig:budget}a). Over three seeds, \fsm{}/one-call/five-call successes are $75/56/63$ of 108 intermediate cases (36 prompts), $124/110/117$ of 156 endpoints (52), and $32/31/31$ of 36 pure-static cases (12). On the 87 reachable intermediate cases, pooled CondSel is $86.2/64.4/72.4\%$. The intermediate micro gain over five calls is $11.1$ points (95\% CI $[0.0,22.2]$, including zero).

\begin{table}[t]
\centering
\small
\setlength{\tabcolsep}{2.8pt}
\begin{tabular}{@{}lcccc@{}}
\toprule
\textbf{Comparison} & Win & Tie & Lose & MOS \\
\midrule
vs.\ InstructPix2Pix & 82 & 9  & 9  & 2.6 / 4.1 \\
vs.\ Step1X-Edit    & 78 & 11 & 11 & 2.9 / 4.1 \\
vs.\ Qwen-Image-Edit & 69 & 14 & 17 & 3.2 / 4.1 \\
\bottomrule
\end{tabular}
\caption{Blind user study (\%). MOS is baseline\,/\,\vigen{}.}
\label{tab:user}
\end{table}

\subsection{Ablation Study}
\begin{figure}[t]
\centering
\includegraphics[width=\columnwidth]{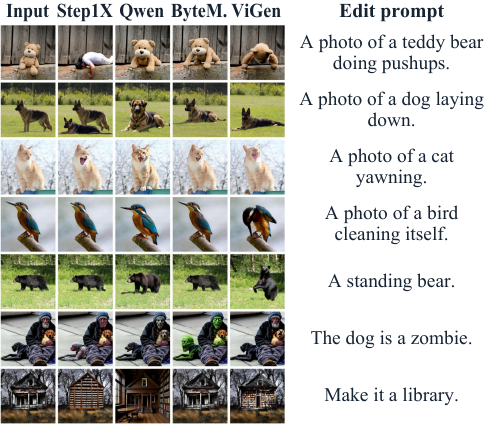}
\caption{Seven representative edits. Columns compare Step1X-Edit, Qwen-Image-Edit, ByteMorpher, and \vigen{}.}
\label{fig:qual}
\end{figure}

Table~\ref{tab:ablation} removes one component at a time under the same backbone, budget, and protocol. Disabling group-relative RL keeps the SFT adapter and head and causes the largest CLIP drop. On fixed candidates, SFT, no-coherence and full checkpoints score $70.3/73.3/77.0\%$ micro StageAcc and $83.7/87.3/91.7\%$ pooled CondSel (252 reachable), with $64/68/75$ intermediate successes out of 108. FSM weights $\lambda_2=2.5,5,10$ yield $228,231,229$ successes in 300. With cached prompts from a frozen \igm{} copy and its loss off, reward training gains $3.3$ points $[-1.0,7.7]$ over hard-label cross-entropy, which discards score magnitudes. Both use the same initialization, candidates, scores and update budget.

\subsection{Training, Cost, Robustness, and Data Engine}

\paragraph{Training progress and evaluator bias.}
Training reward rises overall across seeds $\{0,1,2\}$ (Figure~\ref{fig:budget}b). Before hosted scoring, smart-skip removes the $\approx18\%$ of groups whose mean candidate LPIPS is below $0.02$ and thus provide little learning signal. Separately, averaging five shuffled and inverse-remapped score vectors reduces score--position Spearman correlation from $0.31$ to $0.03$.

\paragraph{Latency and training cost.}
Generation dominates latency: $94$\,s per H100 trajectory plus $2$\,s for FSM gives $96$\,s, versus $102$\,s with the hosted one-call 235B control. The $32{,}000$ trajectories correspond to $\approx836$ H100-equivalent GPU-h; policy optimization uses eight A100-80GB GPUs. Hosted training has a $160$k pre-skip call bound; the $18\%$ group skip yields $\approx131$k executed calls. Separate serial end-to-end timings ($512^2$, eight H100s) are 100\,s for \vigen{} and 88\,s for FLUX.2-dev with \igm{}. Wan accuracy uses $1280\times704$.

\paragraph{Robustness, reachability, and candidate budget.}
Gains persist on artistic, historical, and low-quality inputs, but narrow for fine spatial relocation because a selector cannot recover a configuration absent from the frozen trajectory. We fix $M{=}16$ uniformly sampled candidates and do not claim saturation. Within this candidate set, Reachability bounds recoverable success, while $1-\mathrm{CondSel}$ measures residual error on reachable cases. \vigen{}'s $91.4\%$ CondSel leaves $8.6$ points of candidate-set-specific, not universal, headroom.

\paragraph{Data engine.}
Starting from approximately $3.5$k source images and $12$k synthesized instructions, compliance/preservation filtering, artifact checks, and within-source near-duplicate removal retain approximately $10$k tuples. Training InstructPix2Pix on these pairs raises TEdBench CLIP from $0.267$ to $0.296$. At the same dataset size, five-call 235B target selection reaches $0.289$, with matched sources, instructions, candidates, filters, deduplication and training. Both use the first 10,000 of 10,020 jointly accepted IDs in lexicographic order. Across training seeds $0,1,2$ (inference seed 42), observed \fsm{}/teacher successes are $186/300$ versus $168/300$, including $62/108$ versus $50/108$ intermediate cases.

\subsection{Qualitative Results}

Figure~\ref{fig:qual} shows two recurring advantages. For articulated edits, \vigen{} changes geometry rather than appearance alone: the teddy reaches a supported push-up, the dog lies horizontally, the cat yawns while retaining identity, the bird bends toward its plumage, and the bear rises onto its hind legs. Competing editors often retain the source pose, choose an unrelated posture, or alter identity. For localized edits, \vigen{} zombifies the dog while preserving the seated person and scene, and turns the building into a library-like facade without replacing its structure. ByteMorpher handles several motion rows but changes the person in the zombie example; Qwen-Image-Edit preserves identity but often under-articulates the action.

\section{Conclusion}

We formulate process-sensitive editing as temporal navigation and introduce DynEdit to evaluate completion-stage correctness through StageAcc, Reachability, and conditional selection. \vigen{} jointly learns prompt generation and frame selection through shared DARL-LoRA while freezing the video generator. Fixed-trajectory and factorial controls attribute gains to both roles at the same sampling budget; automatic, human, and downstream results agree. Despite reachability and cost limits, video trajectories provide both editing paths and structured training pairs.

\section*{Acknowledgments}
This research was supported by the National Natural Science Foundation of China (22306048, 62473005, and U24A20761), the Joint Fund of the Zhejiang Provincial Natural Science Foundation of China (\mbox{LLSQN26H090003}), the Sichuan Provincial Natural Science Foundation of China (2026NSFSC1501), the Medical and Health Science Program of Zhejiang Province (2025HY1542), the Zhejiang Province Postdoctoral Research Project Selected Funding (Z12024150), the Shenzhen Science and Technology Program (CYJ20250604145715020 and JCYJ20230807113017035), and the Shenzhen High-Level and Urgently Needed Talent Startup Funding.

We used OpenAI's ChatGPT and Codex to help revise and polish the manuscript.

\bibliography{main}

\end{document}